\pdfoutput=1
\documentclass[conference]{IEEEtran}
\IEEEoverridecommandlockouts
\usepackage{cite}
\usepackage{amsmath,amssymb,amsfonts}
\usepackage{dsfont}
\usepackage{algorithmic}
\usepackage{graphicx}
\usepackage{textcomp}
\usepackage{xcolor}
\def\BibTeX{{\rm B\kern-.05em{\sc i\kern-.025em b}\kern-.08em
    T\kern-.1667em\lower.7ex\hbox{E}\kern-.125emX}}
\usepackage{float}
\usepackage{array}
\usepackage{booktabs}
\usepackage{url}
\usepackage{xurl}
\usepackage[hidelinks]{hyperref}
\usepackage{tikz}
\usetikzlibrary{positioning, arrows.meta, calc, shadows.blur, decorations.pathmorphing, fit, backgrounds}
\definecolor{ink}{RGB}{40,42,54}
\definecolor{datablue}{RGB}{40,90,180}
\definecolor{predgreen}{RGB}{36,134,80}
\definecolor{accentred}{RGB}{170,40,50}
\definecolor{soft}{RGB}{248,249,253}
\allowdisplaybreaks

\newcommand{\tds}{\text{TSHM}}
\newcommand{\price}{\text{\emph{PRiCE}}}
\newcommand{\mb}[1]{\mathbf{#1}}
\newcommand{\mcal}[1]{\mathcal{#1}}
\newcommand{\real}[1]{\mathbb{R}^{#1}}
\newcommand{\prob}[1]{\mathbb{P}\left[#1\right]}
\newcommand{\expect}[2]{\mathbb{E}_{#1}\left[#2\right]}

\newcommand{\cbrace}[1]{\left\{#1\right\}}

\newcommand{\train}{\text{train}}
\newcommand{\val}{\text{val}}
\newcommand{\test}{\text{test}}
\newcommand{\ec}{\mcal{E}_\text{cls}}
\newcommand{\ep}{\mcal{E}_\text{per}}
\newcommand{\eb}{\mcal{E}_\text{back}}
\newcommand{\paren}[1]{\left(#1\right)}

\newcommand{\parendot}{\left( \, . \, \right)}

\begin{document}

\title{PRiCE: A Two-Expert Hybrid Model for \\ Outage Forecasting over Sensor Networks}

\author{\IEEEauthorblockN{Shourya Bose, Tomas Kaljevic, Yu Zhang}
\IEEEauthorblockA{Department of Electrical and Computer Engineering \\
University of California, Santa Cruz \\
\{shbose, tkaljevi, yzhan419\}@ucsc.edu}}

\maketitle

\begin{abstract}
We study weather-induced power outage forecasting as inference over a heterogeneous sensor network, in which spatially distributed outage sensors aggregate customer interruptions and a separate meteorological sensor network supplies weather covariates. The aggregated outage counts are zero-inflated and bursty, and on this task recurrent baselines and autoregressive baselines with weather inputs are often outperformed by a trivial predictor that returns zero on every time step. We propose \price\ (Persistence and Residual Cluster-Expert), a two-stage architecture that exploits the sensor-network structure of the problem along two complementary directions. An autoregressive backbone for each sensor captures its temporal dynamics, and a gradient-boosted residual regressor pools weather information within behavioral clusters of sensors. The cluster expert is aggregated with the persistence value via a shifted geometric mean, motivated by the heavy-tailed conditional distribution of the outage counts. On Michigan and California outage datasets, \price\ improves on multiple comparable models on both root-mean-squared error and mean absolute error in every experiment.
\end{abstract}


\section{Introduction}
\label{sec:intro}

Power outage forecasting is naturally formulated as spatio-temporal inference over a sensor network. Customer interruption measurements at the smart-meter or feeder level are aggregated into spatially distributed outage tallies (e.g., at the county or zip code level), and a separate network of meteorological stations contributes the weather covariates that drive most of the predictable variation. Outage counts at these aggregated sensors are zero-inflated and bursty, recording long stretches of zero outages punctuated by short clusters of high counts~\cite{SS-etal:2018-zeroinflated}. Coupled with the lag between causal weather events and reported outages~\cite{PLW-etal:2021-difficultweather}, this distribution shape can cause standard autoregressive and recurrent models to underperform a baseline that predicts every value to be zero~\cite{EK-eral:2019-zerowins}. The outage forecasting literature has approached this challenge through generalized linear models with Poisson or negative binomial response distributions~\cite{HL-etal:2005-glm1}, ensemble tree methods~\cite{JL-etal:2025}, recurrent architectures~\cite{AM-etal:lstm1}, and \emph{two-stage hurdle} models in which a first-stage classifier predicts whether the outage falls in a discrete set of frequent values and a second-stage regressor models the residual~\cite{PJ:2021-ZIP}.

The structure of these hurdle models recurs across the literature on zero-inflated count regression. One strand mixes a point mass at zero with a discrete count distribution, as in the zero-inflated Poisson model~\cite{lambert1992zero} and the hurdle model~\cite{mullahy1986specification}. The other uses exponential dispersion models such as the Tweedie family with power index $1<p<2$~\cite{tweedie1984}.

In our prior work~\cite{tds} we found outage count distributions to be compatible with the Tweedie assumptions, and proposed a two-stage hurdle model (\tds) with Dirichlet calibration of the probabilities from the first stage and a Tweedie regressor as the second stage, which placed first in the 2025 INFORMS Data Mining Society Data Challenge. The present paper revisits the structure of \tds\ and explores alternative two-stage formulations. We consider decomposing the prediction task into a backbone and a residual, which leads to our proposed two-stage model design.

\emph{Contributions.} We introduce \price, comprising a persistence expert with no parameters that returns the most recently observed reading at each outage sensor, and a cluster expert consisting of an AR(2) backbone for each sensor augmented by a gradient-boosted residual regressor pooled within behavioral clusters of sensors. 
The architecture exploits the sensor-network structure in two complementary ways. The per-sensor AR backbone captures heterogeneous temporal dynamics, while the per-cluster GBDT residual regressor shares weather-related information across statistically related sensors.
The two experts are combined by a shifted geometric mean, which has no fitted weights and requires no tuning on the validation set. We also report an ablation of each component, in which the shifted geometric mean is the only aggregator that stays within $6\%$ of the best variant in every experiment. On the Michigan and California~\cite{eagle} outage datasets, \price\ attains the lowest RMSE and MAE in every experiment among the baselines considered, including \tds\ and the ARIMA family.

\emph{Notation.} Bold symbols denote vectors and matrices, and $[n]:=\cbrace{1,\ldots,n}$. We index sensors by $i\in\mcal{I}$ and time steps by $t\in\mcal{T}$, with $y_{i,t}\geq 0$ the outage count and $\mb{w}_{i,t}\in\real{w}$ the weather covariate. A dot in place of the time index collects values over $\mcal{T}_\train$, as in $y_{i,\cdot}$ and $w_{i,\cdot,f}$ for weather feature $f$. We write $\mathrm{corr}(\mb{a},\mb{b})$ for the Pearson correlation, $p_{99}(\mb{a})$ for the 99th percentile, and $\mcal{N}(\mb{a}_i)$ for normalization across sensors.

\section{Preliminaries}
\label{sec:prelim}

\subsection{Gradient-Boosted Decision Trees}

A gradient-boosted decision tree (GBDT)~\cite{lightgbm} represents a function $F_M\,{:}\,\mcal{X}\to\real{}$ as the additive ensemble $F_M \parendot = F_0\parendot + \sum_{m=1}^M \nu\, h_m\parendot$ of $M$ regression trees fit sequentially. Given a pointwise loss $\mathcal{L}$, a learning rate $\nu\in(0,1]$, and training data $\cbrace{(\mb{x}_n,y_n)}_{n=1}^N$, the recursion is
\begin{align*}
F_0(\mb{x}) &= c^*,  \;\; c^*= \arg\min_{c\in\real{}} \textstyle\sum_{n=1}^N \mathcal{L}(y_n, c), \\
r_{n,m} &= -\left.\tfrac{\partial \mathcal{L}(y_n,\, F(\mb{x}_n))}{\partial F(\mb{x}_n)}\right|_{F\parendot=F_{m-1}\parendot}, \\
\tilde h_m\parendot &= \arg\min_{h\parendot\in\mcal{H}} \textstyle\sum_{n=1}^N \paren{r_{n,m} - h(\mb{x}_n)}^2, \\
b_{j,m} &= \arg\min_{b\in\real{}} \textstyle\sum_{n:\,\mb{x}_n\in R_{j,m}} \mathcal{L}\paren{y_n,\, F_{m-1}(\mb{x}_n)+b}, \\
h_m(\mb{x}) &= \textstyle\sum_{j=1}^{J_m} b_{j,m}\,\mathds{1}\cbrace{\mb{x}\in R_{j,m}}, \\
F_m(\mb{x}) &= F_{m-1}(\mb{x}) + \nu\, h_m(\mb{x}), \quad m\in[M],
\end{align*}
where $\mcal{H}$ is the class of regression trees that partition $\mcal{X}$ into axis-aligned regions, and $R_{j,m}\subset\mcal{X}$, $j\in[J_m]$, are the $J_m$ leaves of $\tilde h_m$ in the feature space $\mcal{X}$. The tree $\tilde h_m$ fixes the partition, and each leaf value $b_{j,m}$ is then set by minimizing the loss within the leaf. We use the absolute error loss $\mathcal{L}(y,\mu) = |y-\mu|$~\cite{friedman2001greedy}, which makes $F_M\parendot$ an estimator of the conditional median of its target, robust to the long tail of the response.

\subsection{Autoregressive Estimation via Yule-Walker}

Let $\tilde y_t$, $t\in[N]$, be a zero-mean weakly stationary process satisfying $\tilde y_t = \sum_{k=1}^p \phi_k\, \tilde y_{t-k} + \varepsilon_t$ with $\varepsilon_t$ white noise. The autoregressive coefficients $\boldsymbol\phi = (\phi_1,\ldots,\phi_p)^\top$ admit the closed-form Yule-Walker estimator~\cite{yule1927method}
\begin{equation}
\boldsymbol\phi = \mb{R}_p^{-1}\,\mb{r}_p,
\quad \mb{r}_p(k) = \rho_k,
\quad \mb{R}_p(j,k) = \rho_{|j-k|},
\label{eq:yw}
\end{equation}
where $\rho_k = \gamma_k/\gamma_0$ and $\gamma_k = (N-k)^{-1}\sum_{t=k+1}^N \tilde y_t \tilde y_{t-k}$. The estimator requires no iterative optimization, and stationarity can be verified directly from the estimated coefficients. We use $p=2$ throughout and require $|\phi_2|<\bar\phi$, $\phi_1+\phi_2<\bar\phi$, $\phi_2-\phi_1<\bar\phi$. While $\bar\phi=1$ ensures stationarity in theory~\cite{box1976time}, we use $\bar\phi=0.99$ to ensure numerical stability of the multi-step recursion. If any condition is violated for a given sensor, we replace the estimator by an AR(1) fit on the same data, $\phi_1=\sum_{t<N}\tilde y_t\tilde y_{t+1}/\sum_{t<N}\tilde y_t^2$ and $\phi_2=0$. Each coefficient is then clipped to $[-\bar\phi,\bar\phi]$.

\section{The \price\ Pipeline}
\label{sec:method}

\subsection{Problem and Splits}

The forecasting task is a spatio-temporal inference problem over a sensor network with two components. The first component comprises $|\mcal{I}|$ outage sensors that report aggregated customer interruptions, while the second component is the meteorological sensor network, whose observations reach each outage sensor through a gridded weather product that supplies the weather covariate $\mb{w}_{i,t}$. We observe $y_{i,t}$ and $\mb{w}_{i,t}$ at every $(i,t)\in\mcal{I}\times\mcal{T}$. Given a lookback horizon $L$ and a lookahead horizon $T$, we seek an estimator $\hat y_{i,t+\tau}$ for each $\tau\in[T]$ from the history $\cbrace{y_{i,s},\mb{w}_{i,s}}_{t-L<s\leq t}$ and the forecast weather $\cbrace{\hat{\mb{w}}_{i,s}}_{t<s\leq t+T}$. Following~\cite{tds}, we split $\mcal{T}$ chronologically into three contiguous time-index sets $\mcal{T}_\train,\mcal{T}_\val,\mcal{T}_\test$ of sizes $L+m_\train T$, $L+m_\val T$, $L+m_\test T$, with the $m_{\{ \, .\, \}}$ values chosen so that the three sets cover $\mcal{T}$. The values of $(m_\train,m_\val,m_\test)$ are reported in Section~\ref{sec:exp}. Forecasts are issued and scored on the last $m_\test T$ hours of $\mcal{T}_\test$, denoted $\mcal{T}_\test^\star$, in $m_\test$ consecutive windows of $T$ hours each, so the 24~h and 48~h experiments are scored on different periods. All parametric components of \price\ are fit using only $\mcal{T}_\train$, while $\mcal{T}_\val$ is used only for early stopping.

\subsection{Pipeline Overview}

\begin{figure}[!tb]
\centering
\begin{tikzpicture}[
  font=\footnotesize,
  >=Stealth,
  node distance=2.5mm and 6mm,
  every node/.style={align=center, inner sep=2.5pt},
  io/.style={draw=gray!70, dashed, rounded corners=2pt, minimum width=70mm},
  blk/.style={draw, rounded corners=2pt, minimum width=32mm},
  inner/.style={draw, rounded corners=2pt, fill=gray!5, minimum width=28mm, font=\scriptsize},
  agg/.style={draw, thick, fill=gray!12, rounded corners=2pt, minimum width=28mm},
  outer/.style={draw, thick, rounded corners=3pt}
]
\node[io] (input) {sensor lookback $y_{i,t-L+1:t}$ and weather $\mb{w}_{i,t-L+1:t},\hat{\mb{w}}_{i,t+\tau}$};

\node[font=\footnotesize, below=5.5mm of input.south, xshift=18mm] (cls_title) {cluster expert\\[-1pt]\scriptsize $\ec = \eb + g_{k(i)}$};
\node[inner, below=2mm of cls_title] (back) {AR(2) backbone $\eb$};
\node[inner, below=3mm of back] (gbdt) {cluster GBDT residual\\[-1pt]\scriptsize $g_{k(i)}(\mb{x}_{i,t,\tau})$};
\node[outer, fit=(cls_title)(back)(gbdt), inner xsep=2mm, inner ysep=1mm] (cls) {};
\node[blk, anchor=north] (per) at ($(cls.north)+(-36mm,0)$) {persistence $\ep$\\[-1pt]\scriptsize $y_{i,t}$};

\node[agg, minimum width=58mm, anchor=north] (geom) at ($(per |- cls.south)!0.5!(cls.south) + (0,-4mm)$) {shifted geometric mean\\[-1pt]\scriptsize $\sqrt{(\ep+\kappa)(\ec+\kappa)}-\kappa$};
\node[below=3.5mm of geom] (yhat) {$\hat y_{i,t+\tau}$};

\coordinate (split) at ($(input.south)+(0,-2.2mm)$);

\draw (input.south) -- (split);
\draw[->] (split) -| (per.north);
\draw[->] (split) -| (cls.north);
\draw[->] (back.south) -- (gbdt.north);
\draw[->] (per.south) -- (per.south |- geom.north);
\draw[->] (cls.south) -- (cls.south |- geom.north);
\draw[->] (geom.south) -- (yhat.north);
\end{tikzpicture}
\caption{Block diagram of \price\ at sensor $i$, time $t$, lookahead $\tau$. Dashed inputs flow into the persistence expert and the cluster expert; a shifted geometric mean of the two with $\kappa=0.5$ yields the forecast.}
\label{fig:pipeline}
\end{figure}
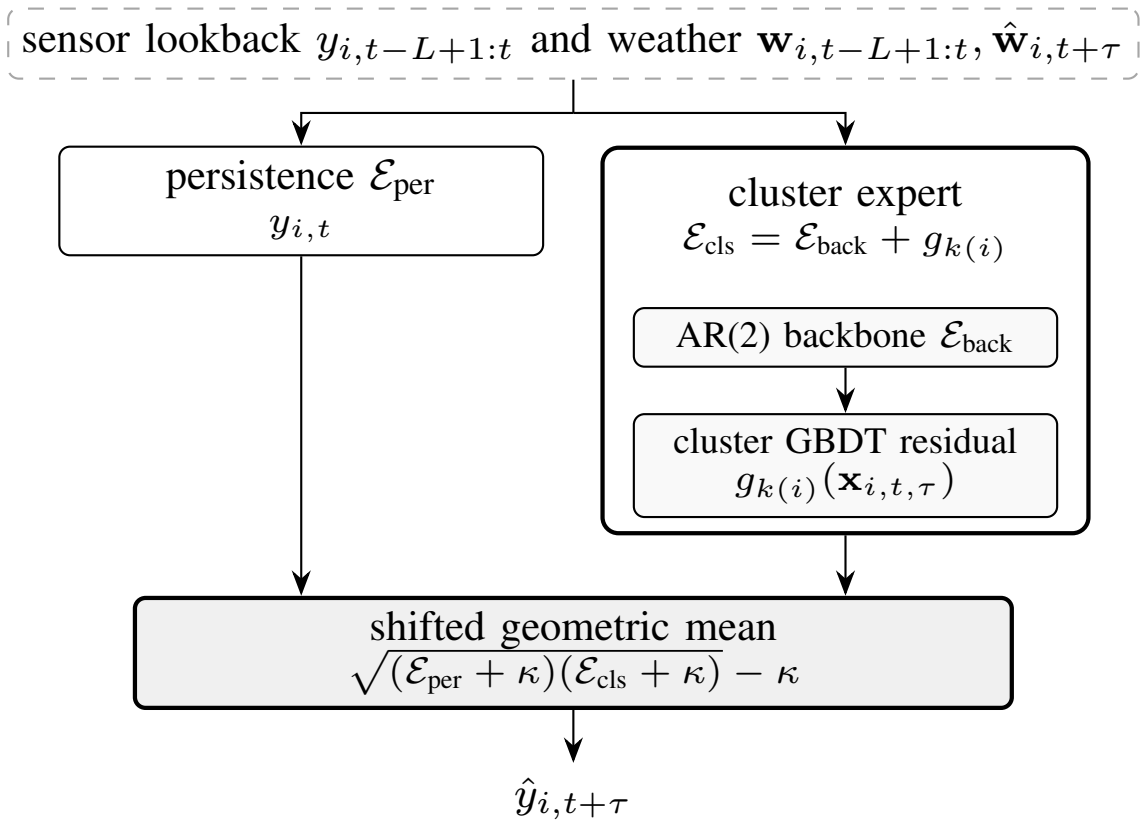

\price\ has the form
\begin{equation}
\hat y_{i,t+\tau} \;=\; \max\cbrace{\sqrt{\paren{\ep+\kappa}\paren{\ec+\kappa}}-\kappa,\;0},
\label{eq:price}
\end{equation}
where both experts are evaluated at each $(i,t,\tau)$, $\ep$ is a parameter-free persistence expert and $\ec$ is a cluster expert built from an autoregressive backbone for each sensor and a GBDT residual regressor for each cluster. Taking the geometric mean of the two shifted predictors is equivalent to averaging $\log(\ep+\kappa)$ and $\log(\ec+\kappa)$, which damps the influence of a single large expert value under a heavy-tailed response~\cite{box1964analysis}. Since outage counts are often zero, a standard geometric mean collapses to zero whenever either expert predicts zero, regardless of the other expert's prediction. The shift $\kappa>0$ prevents this collapse when only one expert predicts zero. It is fixed at $0.5$ and is not tuned, so the aggregator has no fitted weights. Both predictors are non-negative, so the expression is well-defined. The pipeline at a single $(i,t,\tau)$ is shown in Fig.~\ref{fig:pipeline}.

\subsection{Persistence Expert}
\label{sec:persist}

The persistence expert is $\ep(i,t,\tau) = y_{i,t}$ for every $\tau\in[T]$, the last outage count observed before the forecast window. The expert has no parameters and no training procedure.

\subsection{Cluster Expert}
\label{sec:cluster}

The cluster expert combines an autoregressive backbone for each sensor with a gradient-boosted residual regressor for each cluster. For each sensor $i\in\mcal{I}$, we estimate $(\phi_{i,1},\phi_{i,2})$ via Yule-Walker~\eqref{eq:yw} applied to the centered training sequence $\cbrace{y_{i,t}-\mu_i}_{t\in\mcal{T}_\train}$, with sensor mean $\mu_i = |\mcal{T}_\train|^{-1}\sum_{t\in\mcal{T}_\train}y_{i,t}$. The $\tau$-step backbone forecast is computed by the recursion
\begin{equation*}
\check y_{i,t+\tau} = \phi_{i,1}\paren{\check y_{i,t+\tau-1}-\mu_i} + \phi_{i,2}\paren{\check y_{i,t+\tau-2}-\mu_i} + \mu_i,
\end{equation*}
initialized at $\check y_{i,t}=y_{i,t}$ and $\check y_{i,t-1}=y_{i,t-1}$, and we set $\eb(i,t,\tau) = \max\cbrace{\check y_{i,t+\tau},0}$ to enforce non-negativity.

The sensors are then partitioned into $K$ behavioral clusters by $k$-means on the seven-dimensional normalized feature vector $\mcal{N}(\mb{s}_i)$ computed on $\mcal{T}_\train$. The vector $\mb{s}_i$ comprises $\log(1+\mu_i)$, $\log(1+p_{99}(y_{i,\cdot}))$, $\log(1+\sigma_i)$, the lag-1 autocorrelation, the mean of the five largest absolute correlations $|\mathrm{corr}(y_{i,\cdot},w_{i,\cdot,f})|$ across weather variables, the fraction of zeros, and the fraction of observations exceeding $p_{99}(y_{i,\cdot})$, where $\sigma_i$ is the standard deviation of $y_{i,\cdot}$. We write $k\,{:}\,\mcal{I}\to[K]$ for the resulting cluster assignment map. We select $K\in\cbrace{3,4,5,6,8}$ by maximizing the silhouette score~\cite{rousseeuw1987silhouettes}. The clustering exploits the heterogeneity of the sensor network, since sensors that differ in outage scale, sparsity, and weather sensitivity receive different residual regressors.

For each cluster $k\in[K]$, with $C_k=\cbrace{i\in\mcal{I}:k(i)=k}$ the sensors mapped to cluster $k$, we fit a GBDT regressor $g_k:\real{d}\to\real{}$ on the dataset $\mcal{D}_k=\cbrace{(\mb{x}_{i,t,\tau},\,r_{i,t,\tau})}$ indexed by $i\in C_k$, $\tau\in[T]$, and the forecast origins $t$ whose lookback and lookahead lie in $\mcal{T}_\train$, with regression target $r_{i,t,\tau}=y_{i,t+\tau}-\eb(i,t,\tau)$, the AR(2) forecast residual at lookahead $\tau$. The cluster expert applies the GBDT for sensor $i$'s cluster to the feature vector at test time and clips at zero,
\begin{equation}
\ec(i,t,\tau) \;=\; \max\cbrace{\eb(i,t,\tau) + g_{k(i)}(\mb{x}_{i,t,\tau}),\,0}.
\label{eq:cluster}
\end{equation}
Fitting $g_k$ to the AR(2) residual rather than directly to $y$ follows the hybrid statistical and machine learning approach of~\cite{zhang2003hybrid}, which separates autoregressive structure from nonlinear corrections.

The feature vector $\mb{x}_{i,t,\tau}$ concatenates the sensor index $i$, the lookahead $\tau$, the AR(2) backbone forecast $\eb(i,t,\tau)$, the persistence value $y_{i,t}$, the lookback summary statistics $\paren{\bar y_i^{(L)},\sigma_i^{(L)},\max y_i^{(L)}}$ of $y_{i,t-L+1:t}$, the number $z_{i,t}$ of consecutive hours with zero outages ending at $t$, the lookback weather aggregates $\paren{\bar{\mb{w}}_{i,t-L+1:t},\,\max\,\mb{w}_{i,t-L+1:t}}$, the weather at the target hour $t+\tau$, and the cyclical encoding of hour of day, day of week, and month of year. The weather covariates are the $w=24$ variables ranked highest by the mean over sensors of $|\text{corr}(y_{i,\cdot},w_{i,\cdot,f})|$ on $\mcal{T}_\train$. The Michigan weather comes from HRRR~\cite{hrrr} and has 109 variables, so the ranking selects a subset, which differs slightly between the 24~h and 48~h experiments. The California weather comes from ERA5~\cite{era} and has exactly 24 variables, so all are used. For models trained with weather covariates, actual weather $\mb{w}_{i,t+\tau}$ at the target hour is used during training and validation. At test time the lookback uses actual weather and the target hour uses a zero-shot TimesFM~3.0 forecast $\hat{\mb{w}}_{i,t+\tau}$~\cite{timesfm3}, produced separately for each sensor and variable. California's precipitation \texttt{tp} is not among the forecasts and is held at its last observed value.

\section{Experimental Evaluation}
\label{sec:exp}

\subsection{Datasets, Baselines, and Metrics}

We use the same Michigan and California datasets as~\cite{tds}.\footnote{Code is available at \href{https://github.com/shourya01/price_outage_forecasting_model}{\nolinkurl{github.com/shourya01/price\_outage\_forecasting\_model}}.} Each dataset is naturally viewed as a sensor network in which each sensor aggregates outage observations from its distribution feeders and the weather covariates are sourced from gridded weather products, HRRR for Michigan and the ERA5 reanalysis~\cite{era} for California, which themselves fuse observations from meteorological stations and satellite instruments. Michigan comprises hourly outage counts for 83 sensors at the county level over three months (1 April to 30 June 2023) from the 2025 INFORMS data challenge~\cite{dmda}. California comprises hourly counts for 58 sensors at the county level over two years (2019 to 2020) from EAGLE-I~\cite{eagle}, with missing periods imputed at zero following~\cite{example}. The two evaluation metrics, computed over the scored hours $\mcal{T}_\test^\star$ and averaged over sensors, are
\begin{align*}
\text{RMSE} &= \tfrac{1}{|\mcal{I}|}\textstyle\sum_{i\in\mcal{I}}\sqrt{\tfrac{1}{|\mcal{T}_\test^\star|}\sum_{t\in\mcal{T}_\test^\star}(y_{i,t}-\hat y_{i,t})^2}, \\
\text{MAE} &= \tfrac{1}{|\mcal{I}||\mcal{T}_\test^\star|}\textstyle\sum_{i\in\mcal{I}}\sum_{t\in\mcal{T}_\test^\star}|y_{i,t}-\hat y_{i,t}|.
\end{align*}
We compare \price\ against the following methods.
\begin{itemize}
\item \emph{All-Zeros} predicts $\hat y_{i,t}=0$ at every $(i,t)$.
\item \emph{ARIMA(1,0,1)}~\cite{box1976time} is an autoregressive model for each sensor with one autoregressive and one moving average term and no intercept, fit by maximum likelihood on all hours before the test targets. The triple $(p,d,q)=(1,0,1)$ is selected by validation grid search in~\cite{tds}.
\item \emph{ARIMAX(1,0,1)} extends ARIMA(1,0,1) with the 24 weather variables as exogenous regressors, using actual weather for fitting and updating and weather forecast by TimesFM over the window being predicted.
\item \emph{LSTM} is a recurrent network with one layer and hidden size 128 (Michigan) or 256 (California), trained across sensors on the lookback of outages and weather and the weather of the target hours (actual in training, forecast at test time).
\item \emph{LSTM (Sparsity Clustering)} partitions sensors into three groups by the fraction of zeros in the training set at the thresholds $0.40$ and $0.80$ and trains a separate LSTM with the same hyperparameters per group.
\item \emph{ZIP} is a zero-inflated Poisson model in which $\pi(\mb{x}) = \prob{y=0\mid\mb{x}}$ from a point mass component at zero is parameterized by a binary GBDT and the conditional rate $\lambda(\mb{x}) = \expect{}{y\mid\mb{x},y>0}$ by a GBDT with Poisson loss fit on the samples with $y>0$, with $\hat y = (1-\hat\pi)\hat\lambda$. Both stages use the \price\ features except $\eb$.
\item \emph{\tds} is the two-stage hurdle model introduced in~\cite{tds}. An occurrence classifier is followed by a Tweedie regressor in the compound Poisson-Gamma sub-class~\cite{tweedie1984,smyth2002fitting} fit on the positive counts, in place of the Poisson rate $\lambda(\mb{x})$ of ZIP, and forecasts are recursive over the horizon.
\item \emph{TimesFM 3.0 (zero-shot)} applies the pretrained TimesFM~3.0 model~\cite{timesfm3} without any training to the last 48~h of outages of each sensor, with the weather variables as covariates (actual over the lookback, forecast over the horizon), and uses the median forecast.
\end{itemize}

\subsection{Hyperparameters}

We fix lookback $L=48$, learning rate $\nu=0.03$, $400$ boosting rounds with early stopping at patience 30, and absolute error loss across all four experiments. Tree complexity is 31 leaves on Michigan and 63 leaves on California. This and the training stride below are the only hyperparameters of \price\ that differ between the two datasets. The split sizes are $m_\val=m_\test=5$ for Michigan and $m_\val=m_\test=30$ for California; $m_\train$ is fixed by the total horizon at approximately $74$, $32$, $665$, and $302$ for the four experiments respectively. The cluster count $K$ is set by silhouette score, which yields $K=4$ (Michigan 24~h), $K=3$ (Michigan 48~h), $K=5$ (California 24~h), $K=3$ (California 48~h). The training stride along the time axis is 4 on Michigan and 8 on California to control sample density. The 24 ERA5 weather variables used as covariates for California are listed in Table~\ref{tab:weather}.

\begin{table}[!tb]
\centering
\caption{Weather covariates for California (ERA5 reanalysis~\cite{era}). The HRRR variables selected for Michigan differ.}
\label{tab:weather}
\resizebox{\linewidth}{!}{%
\begin{tabular}{>{\raggedright\arraybackslash}p{0.3\columnwidth}>{\raggedright\arraybackslash}p{0.95\columnwidth}}
\toprule
Type & Variables \\
\midrule
Wind & \texttt{u10} (10m zonal wind), \texttt{v10} (10m meridional wind), \texttt{gust} (10m wind gust), \texttt{max\_10si} (max 10m wind speed), \texttt{blh} (boundary-layer height) \\
Temperature/moisture & \texttt{t2m} (2m air temperature), \texttt{d2m} (2m dew point), \texttt{cape} (convective available potential energy) \\
Pressure & \texttt{sp} (surface pressure), \texttt{pres} (pressure) \\
Cloud cover & \texttt{lcc} (low), \texttt{mcc} (medium), \texttt{hcc} (high), \texttt{tcc} (total) \\
Column / precipitable water & \texttt{tcolw} (total column water), \texttt{pwat} (precipitable water), \texttt{tp} (total precipitation) \\
Radiation and heat fluxes & \texttt{sdswrf} (downward shortwave), \texttt{sdlwrf} (downward longwave), \texttt{suswrf} (upward shortwave), \texttt{sulwrf} (upward longwave), \texttt{ishf} (sensible heat flux), \texttt{slhtf} (latent heat flux) \\
Surface type & \texttt{lsm} (land-sea mask) \\
\bottomrule
\end{tabular}}
\end{table}

\subsection{Main Results}

Table~\ref{tab:main} reports the sensor-averaged RMSE and MAE on the test set. \price\ attains the lowest error across all experiments on both metrics. ARIMA(1,0,1) achieves the second-lowest error in seven of the eight comparisons, while ZIP ranks second in California 48~h RMSE, where \price\ achieves a reduction of $5.4$. Compared with ARIMA(1,0,1), \price\ reduces RMSE by $16.0$-$31.9$ and MAE by $10.0$-$21.9$.

\begin{table*}[!t]
\centering
\caption{RMSE and MAE per sensor on the test set. Lower is better. The lowest in each column is in bold; the second lowest is underlined.}
\label{tab:main}
\resizebox{0.8\linewidth}{!}{%
\begin{tabular}{lcccccccc}
\toprule
& \multicolumn{4}{c}{\textbf{Michigan}} & \multicolumn{4}{c}{\textbf{California}} \\
\cmidrule(lr){2-5} \cmidrule(lr){6-9}
Method & RMSE (24h) & MAE (24h) & RMSE (48h) & MAE (48h) & RMSE (24h) & MAE (24h) & RMSE (48h) & MAE (48h) \\
\midrule
All-Zeros & 490.898 & 254.866 & 362.321 & 138.716 & 2061.834 & 646.408 & 1909.216 & 551.504 \\
ARIMA(1,0,1) & \underline{430.722} & \underline{210.042} & \underline{331.733} & \underline{125.984} & \underline{1887.376} & \underline{560.134} & 1825.510 & \underline{520.916} \\
ARIMAX(1,0,1) & 436.141 & 217.702 & 331.997 & 130.349 & 2383.833 & 1093.613 & 2417.197 & 1172.344 \\
LSTM & 478.298 & 257.450 & 368.224 & 164.244 & 2109.166 & 876.721 & 2128.202 & 924.457 \\
LSTM (Sparsity Cl.) & 471.988 & 242.889 & 360.210 & 148.775 & 2021.799 & 730.911 & 2302.310 & 910.165 \\
ZIP & 463.130 & 247.050 & 349.468 & 146.932 & 1902.870 & 630.093 & \underline{1814.865} & 639.387 \\
\tds & 451.260 & 235.845 & 343.960 & 142.096 & 1917.710 & 667.688 & 1850.304 & 662.808 \\
TimesFM 3.0 (zero-shot) & 458.936 & 231.907 & 349.513 & 135.264 & 2046.472 & 638.260 & 2522.160 & 681.504 \\
\textbf{\price} & \textbf{402.323} & \textbf{188.134} & \textbf{309.690} & \textbf{116.020} & \textbf{1855.494} & \textbf{549.300} & \textbf{1809.473} & \textbf{510.592} \\
\bottomrule
\end{tabular}}
\end{table*}

\subsection{Ablation Studies}
\label{sec:ablation}

Table~\ref{tab:ablation} reports four ablations of \price. The component ablation drops each expert; the backbone ablation replaces $\eb$ by ARIMA(1,0,1) or AR(1) and retrains the residual regressors; the aggregator ablation replaces the shifted geometric mean by an arithmetic mean or a convex combination tuned on the validation set; and the weather ablation replaces the weather at the target hour by the last observed weather $\mb{w}_{i,t}$, in training and at test time. The component and aggregator rows are computed from the two experts of the full model. The ARIMA(1,0,1) backbone also passes its last one-step-ahead residual to the regressor, since its forecast depends on it.

\begin{table}[!tb]
\centering
\caption{Test RMSE for four ablations of \price.}
\label{tab:ablation}
\resizebox{0.8\linewidth}{!}{%
\begin{tabular}{lcccc}
\toprule
Variant & MI 24h & MI 48h & CA 24h & CA 48h \\
\midrule
\multicolumn{5}{l}{\emph{Component (drops one expert)}} \\
$\ep$ alone & 426.230 & 348.092 & 2099.402 & 2451.595 \\
$\ec$ alone & 439.654 & 335.829 & 1846.408 & 1757.977 \\
\midrule
\multicolumn{5}{l}{\emph{Backbone (replaces $\eb$)}} \\
ARIMA(1,0,1) & 401.602 & 306.698 & 1855.843 & 1825.904 \\
AR(1) & 399.109 & 308.929 & 1849.936 & 1812.507 \\
\midrule
\multicolumn{5}{l}{\emph{Aggregator (replaces the shifted geometric mean)}} \\
Arithmetic mean & 379.670 & 300.834 & 1887.964 & 1957.985 \\
Convex (val-tuned $\alpha$) & 439.654 & 335.829 & 1839.399 & 1763.198 \\
\midrule
\multicolumn{5}{l}{\emph{Weather (replaces $\hat{\mb{w}}_{i,t+\tau}$)}} \\
Persistence ($\hat{\mb{w}}_{i,t+\tau}=\mb{w}_{i,t}$) & 404.351 & 309.888 & 1857.704 & 1833.107 \\
\midrule
\price\ (full) & 402.323 & 309.690 & 1855.494 & 1809.473 \\
\bottomrule
\end{tabular}}
\end{table}

\subsection{Discussion}

When test-set outage magnitudes substantially exceed those observed during training, learned models may struggle to extrapolate reliably. Persistence requires neither extrapolation nor parameter estimation, making it a useful complement to the learned cluster expert under distribution shifts. In Michigan 24~h, the test-set $p_{99}$ exceeds its training-set counterpart at seven of the ten most active sensors by a factor of up to $7$. Persistence achieves an RMSE of $426.2$, outperforming every baseline in Table~\ref{tab:main}.

Sensor heterogeneity motivates individual AR models, as lag-1 autocorrelations range from $0.36$ to $0.98$ across the 83 Michigan sensors. The partial autocorrelation at lag 2 is significant at the $5\%$ level for $83\%$ of Michigan sensors and $90\%$ of California sensors. When selecting among orders one to three, the Bayesian information criterion favors AR(1) for at most $16\%$ and $2\%$ of sensors, respectively. Furthermore, $28$-$30\%$ of Michigan and $10\%$ of California AR(2) models have complex roots, representing damped oscillations that AR(1) cannot capture. Although replacing AR(2) with AR(1) changes test RMSE by at most $0.8\%$ (Table~\ref{tab:ablation}), favoring AR(1) in three experiments, we retain AR(2) as the lowest-order AR model capable of capturing the observed second-lag dependence.

Although the full model does not achieve the lowest RMSE in any ablation experiment (Table~\ref{tab:ablation}), it performs consistently across datasets. In Michigan, each expert alone increases RMSE by $23.9$-$38.4$. In California, the cluster expert alone reduces RMSE by $9.1$ and $51.5$ for the 24~h and 48~h horizons, respectively, while persistence increases it by $243.9$ and $642.1$. Arithmetic aggregation outperforms shifted geometric aggregation in Michigan by $22.7$ and $8.9$ RMSE units but underperforms in California by $32.5$ and $148.5$. The validation-tuned convex combination assigns persistence weights of $\alpha=0$ in Michigan and $\alpha=0.10$ in California. The shifted geometric mean is the only aggregator consistently within $6\%$ of the best-performing variant across all four experiments, whereas arithmetic aggregation exceeds the minimum by $11.4\%$ in California 48~h and the tuned convex combination by $15.8\%$ in Michigan 24~h.

Replacing forecast weather with weather persistence increases test RMSE by only $2.0$, $0.2$, $2.2$, and $23.6$ units across the four experiments (at most $1.3\%$). This suggests that lookback weather aggregates may already capture much of the predictive information provided by future weather at these horizons.

The resulting architecture preserves sensor-specific temporal dynamics while sharing weather-related information among statistically similar sensors. Unlike the discrete-continuous hurdle decomposition of \tds, \price\ adopts an additive backbone-residual decomposition that achieves higher accuracy on this benchmark. The closed-form per-sensor Yule-Walker estimation and per-cluster GBDT training facilitate extensions to finer-grained feeder- or smart-meter-level outage forecasting.

\section{Conclusion}
\label{sec:con}

We presented \price, a two-expert hybrid model for outage forecasting that exploits the heterogeneous temporal dynamics of individual sensors and shared statistical structure across sensors. \price\ outperforms all competing baselines in both RMSE and MAE across the four experiments. Future work includes extending the framework to finer-grained outage data at the feeder or smart-meter level and developing a distributed implementation in which sensors fit their AR backbones locally and exchange only cluster identifiers and compact representations of the cluster-level residual regressors.

\bibliographystyle{ieeetr}
\bibliography{refs}

\begin{thebibliography}{10}

\bibitem{SS-etal:2018-zeroinflated}
S.~Shashaani, S.~D. Guikema, C.~Zhai, J.~V. Pino, and S.~M. Quiring,
  ``Multi-stage prediction for zero-inflated hurricane induced power outages,''
  {\em IEEE Access}, vol.~6, pp.~62432--62449, 2018.

\bibitem{PLW-etal:2021-difficultweather}
P.~L. Watson, M.~Koukoula, and E.~Anagnostou, ``Influence of the
  characteristics of weather information in a thunderstorm-related power outage
  prediction system,'' {\em Forecasting}, vol.~3, no.~3, pp.~541--560, 2021.

\bibitem{EK-eral:2019-zerowins}
E.~Kabir, S.~D. Guikema, and S.~M. Quiring, ``Predicting thunderstorm-induced
  power outages to support utility restoration,'' {\em IEEE Transactions on
  Power Systems}, vol.~34, no.~6, pp.~4370--4381, 2019.

\bibitem{HL-etal:2005-glm1}
H.~Liu, R.~A. Davidson, D.~V. Rosowsky, and J.~R. Stedinger, ``Negative
  binomial regression of electric power outages in hurricanes,'' {\em Journal
  of Infrastructure Systems}, vol.~11, no.~4, pp.~258--267, 2005.

\bibitem{JL-etal:2025}
J.~Lee, Z.~Zhang, and S.~G. Paal, ``A data-driven approach to predicting power
  outages during winter storms in the southern {U}.{S}. leveraging
  nonparametric machine learning models,'' {\em Computational Urban Science},
  vol.~5, p.~62, Nov. 2025.

\bibitem{AM-etal:lstm1}
M.~Abaas, R.~A. Lee, and P.~Singh, ``Long short-term memory customer-centric
  power outage prediction models for weather-related power outages,'' in {\em
  2022 IEEE Green Energy and Smart System Systems (IGESSC)}, pp.~1--6, 2022.

\bibitem{PJ:2021-ZIP}
J.~Pan, ``Statistical modeling for the effects of vegetative growth on power
  distribution system reliability,'' {\em Frontiers in Applied Mathematics and
  Statistics}, vol.~Volume 7 - 2021, 2021.

\bibitem{lambert1992zero}
D.~Lambert, ``Zero-inflated {P}oisson regression, with an application to
  defects in manufacturing,'' {\em Technometrics}, vol.~34, no.~1, pp.~1--14,
  1992.

\bibitem{mullahy1986specification}
J.~Mullahy, ``Specification and testing of some modified count data models,''
  {\em Journal of Econometrics}, vol.~33, no.~3, pp.~341--365, 1986.

\bibitem{tweedie1984}
M.~C.~K. Tweedie, ``An index which distinguishes between some important
  exponential families,'' in {\em Statistics: Applications and New Directions,
  Proceedings of the Indian Statistical Institute Golden Jubilee International
  Conference} (J.~K. Ghosh and J.~Roy, eds.), pp.~579--604, Calcutta: Indian
  Statistical Institute, 1984.

\bibitem{tds}
S.~Bose, T.~Kaljevic, and Y.~Zhang, ``{INFORMS} 2025 data mining challenge
  submission.''
  \url{https://github.com/shourya01/hurdle_model_outage_forecasting}, 2025.

\bibitem{eagle}
V.~Tansakul, A.~Myers, S.~Tennille, M.~Broughton, M.~Denman, A.~Hamaker,
  J.~Huihui, E.~Johnson, K.~Medlen, R.~Moncrief, {\em et~al.}, ``Eagle-i power
  outage data 2023.,'' tech. rep., Oak Ridge National Laboratory (ORNL), Oak
  Ridge, TN (United States). Oak~\ldots, 2024.

\bibitem{lightgbm}
G.~Ke, Q.~Meng, T.~Finley, T.~Wang, W.~Chen, W.~Ma, Q.~Ye, and T.-Y. Liu,
  ``Lightgbm: A highly efficient gradient boosting decision tree,'' in {\em
  Advances in Neural Information Processing Systems} (I.~Guyon, U.~V. Luxburg,
  S.~Bengio, H.~Wallach, R.~Fergus, S.~Vishwanathan, and R.~Garnett, eds.),
  vol.~30, Curran Associates, Inc., 2017.

\bibitem{friedman2001greedy}
J.~H. Friedman, ``Greedy function approximation: a gradient boosting machine,''
  {\em Annals of Statistics}, vol.~29, no.~5, pp.~1189--1232, 2001.

\bibitem{yule1927method}
G.~U. Yule, ``On a method of investigating periodicities in disturbed series,
  with special reference to {W}olfer's sunspot numbers,'' {\em Philosophical
  Transactions of the Royal Society of London, Series A}, vol.~226,
  pp.~267--298, 1927.

\bibitem{box1976time}
G.~E.~P. Box and G.~M. Jenkins, {\em Time Series Analysis: Forecasting and
  Control}.
\newblock San Francisco, CA: Holden-Day, revised~ed., 1976.

\bibitem{box1964analysis}
G.~E.~P. Box and D.~R. Cox, ``An analysis of transformations,'' {\em Journal of
  the Royal Statistical Society: Series B (Methodological)}, vol.~26, no.~2,
  pp.~211--243, 1964.

\bibitem{rousseeuw1987silhouettes}
P.~J. Rousseeuw, ``Silhouettes: a graphical aid to the interpretation and
  validation of cluster analysis,'' {\em Journal of Computational and Applied
  Mathematics}, vol.~20, pp.~53--65, 1987.

\bibitem{zhang2003hybrid}
G.~P. Zhang, ``Time series forecasting using a hybrid {ARIMA} and neural
  network model,'' {\em Neurocomputing}, vol.~50, pp.~159--175, 2003.

\bibitem{hrrr}
D.~C. Dowell, C.~R. Alexander, E.~P. James, {\em et~al.}, ``The
  {H}igh-{R}esolution {R}apid {R}efresh ({HRRR}): An hourly updating
  convection-allowing forecast model. {P}art {I}: Motivation and system
  description,'' {\em Weather and Forecasting}, vol.~37, pp.~1371--1395, 2022.

\bibitem{era}
H.~Hersbach, B.~Bell, P.~Berrisford, S.~Hirahara, A.~Hor{\'a}nyi,
  J.~Mu{\~n}oz-Sabater, J.~Nicolas, C.~Peubey, R.~Radu, D.~Schepers, {\em
  et~al.}, ``The era5 global reanalysis,'' {\em Quarterly journal of the royal
  meteorological society}, vol.~146, no.~730, pp.~1999--2049, 2020.

\bibitem{timesfm3}
A.~Jain and R.~Sen, ``{TimesFM}-3: A zero-shot foundation model for
  multivariate forecasting.'' Google Research Blog, 2026.
\newblock
  \url{https://research.google/blog/timesfm-3-a-zero-shot-foundation-model-for-multivariate-forecasting/}.

\bibitem{dmda}
{INFORMS Data Mining Society}, ``{D}{M}{D}{A}{W}orkshop2025 - {D}ata
  {C}hallenge.''
  \url{https://sites.google.com/view/dmdaworkshop2025/data-challenge}, 2025.

\bibitem{example}
S.~Saki, G.~Sofia, B.~Kar, and E.~Anagnostou, ``A multi-year analysis of the
  impact of heatwaves and compound weather events on power outages,'' {\em
  Scientific Reports}, vol.~15, no.~1, p.~30846, 2025.

\bibitem{smyth2002fitting}
G.~K. Smyth and B.~J{\o}rgensen, ``Fitting {T}weedie's compound {P}oisson model
  to insurance claims data,'' {\em ASTIN Bulletin}, vol.~32, no.~1,
  pp.~143--157, 2002.

\end{thebibliography}

\end{document}